\documentclass{NAV}
\Year{2026}
\makeatletter
\def\@journal@title{Preprint. Under review.}
\renewcommand{\copyright@line}{}
\gdef\doi@string{}
\renewcommand{\titlepageheadline}{%
  \vbox to 2\baselineskip{%
    \hbox to \textwidth{%
      \parbox{\textwidth}{%
        \fontsize{8}{10}\selectfont
        {\@journal@title}}}%
    \vss}}
\usepackage{etoolbox}
\patchcmd{\@maketitle}{\fontsize{22}{24}}{\fontsize{18}{22}}{}{}
\patchcmd{\@maketitle}{\vspace{17\p@}}{\vspace{12\p@}}{}{}
\makeatother

\usepackage{booktabs}
\usepackage{multirow}
\usepackage{needspace}
\usepackage{placeins}
\usepackage{tikz}
\usetikzlibrary{arrows.meta,positioning}
\hypersetup{colorlinks=true,urlcolor=black,linkcolor=black,citecolor=black}
\renewcommand{\email}[1]{\newline{\normalfont\upshape E-mail: \href{mailto:#1}{#1}}}

\newif\ifguide \guidefalse
\definecolor{guidebg}{rgb}{0.92,0.97,0.92}
\definecolor{guidefr}{rgb}{0.20,0.50,0.20}
\newcommand{\guide}[1]{\ifguide\mbox{}\par\smallskip\noindent\fcolorbox{guidefr}{guidebg}{\parbox{\dimexpr\textwidth-2\fboxsep-2\fboxrule}{\footnotesize\textbf{GUIDE.} #1}}\par\smallskip\fi}
\begin{document}

\title[Fed. forecasting for data-sparse vessels]{%
Federated Short-Term Trajectory Forecasting\\
for Data-Sparse Vessels in New York Harbor}

\author[B. S. Ciftler]{Bekir Sait Ciftler}

\address{University of Doha for Science and Technology, Doha, Qatar%
\email{bekir.ciftler@udst.edu.qa}}

\begin{abstract}
Federated learning enables vessels to train a shared trajectory-forecasting model without pooling raw data, often for craft with limited local history. This study evaluates that premise on Automatic Identification System (AIS) data for 969 vessels in New York Harbor (5\,min ahead). Pre-specified federated averaging (FedAvg) reduced mean error for vessels with one to three training passages by 35--41\,m versus local models, but did not outperform constant-velocity extrapolation (429\,m; +10 to +16\,m, intervals including zero); that null is driven largely by sailing and pleasure craft. Equal client weighting outperformed constant velocity for these vessels ($-$25\,m) at a fleet-wide per-forecast cost (+39\,m); combining it with per-vessel fine-tuning largely resolved that trade-off. A pre-registered eight-week replication reproduced all four Stage~1 outcomes: sample-count FedAvg again failed to reject the null against constant velocity for sparse vessels, while equal weighting, its per-forecast cost, and fine-tuning were confirmed. Client weighting and personalisation, rather than federation itself, determine which vessels benefit.
\end{abstract}


\maketitle
\guide{Up to about 150 words, one paragraph: aims, scope, conclusions. The draft is $\approx$145 words including the replication sentence. Keep the order: motivation, data and design, primary result (the honest negative), two secondary results, replication, take-home message. No citations, no undefined acronyms.}

\section{Introduction}
\guide{$\approx$800 words. Four moves: (1) why short-term prediction matters for navigation; (2) why federated, and that AIS is used here as a measurable stand-in for private onboard data, so the study measures learning behaviour, not privacy; (3) the gap: vessel-level benefit for data-poor clients, physics baselines and paired, pre-specified comparisons are missing; (4) research question and 3--4 contributions. Do not promise privacy or security results. Define every acronym at first use.}

Short-term prediction of vessel motion underpins collision avoidance, vessel traffic services (VTS), and port operations. Over a few minutes, constant-velocity extrapolation of Automatic Identification System (AIS) speed over ground (SOG) and course over ground (COG) is a strong reference, and is tested here alongside constant-turn-rate and linear-fit kinematics, while data-driven models learn manoeuvring patterns that kinematics cannot capture \citep{capobianco2021,tritsarolis2024}. Such models need trajectory history, and the vessels that are seen least often (such as visiting craft, small commercial vessels, and leisure craft) are exactly those for which a vessel-specific model is least reliable.

Federated learning (FL) \citep{mcmahan2017} offers a way for vessels, operators, or ports to train a shared model without exchanging raw data: each participant trains locally and only model updates are aggregated. For vessels with limited trajectory history, the premise is that the shared model transfers what other vessels have learned. In practice, however, vessel behaviour is highly heterogeneous, and the federated objective is usually weighted by data volume, so a shared model may mainly learn the motion of the busiest vessels \citep{li2020fedprox,li2020qffl}.

Because AIS broadcasts are public, federating them is not itself a privacy requirement. Here, AIS serves as an open, reproducible proxy for commercially sensitive onboard records (such as engine state, radar tracks, and voyage plans) that cannot be shared for research yet exhibit similar cross-vessel heterogeneity and participation skew. This study therefore focuses on learning behaviour, evaluating whether federated training benefits vessels with limited local history relative to both local training and the kinematic baseline they would otherwise use.

Prior studies of federated maritime trajectory forecasting have compared federated models against centralised models using fleet-aggregate error metrics \citep{tritsarolis2024,zheng2024efvtp}. No prior study, however, has evaluated per-vessel benefits for data-sparse craft against a kinematic reference using paired comparisons and a pre-specified analysis protocol.

This paper makes four contributions:
\begin{itemize}
\item a pre-specified, vessel-level evaluation of FL for 5-min forecasting on 969 vessels, with paired differences and vessel-bootstrap confidence intervals, and a pre-registered replication on eight previously unseen weeks;
\item a vessel-level finding that federated averaging outperforms local training for data-sparse vessels but does not outperform constant-velocity extrapolation under sample-count weighting;
\item evidence that client weighting determines whose traffic the shared model serves, and that per-vessel fine-tuning makes federated training competitive with centralised training;
\item an open, one-command replication package, including a public decision log.
\end{itemize}

Section~\ref{sec:related} reviews short-term vessel forecasting and federated learning in the maritime domain. Section~\ref{sec:data} describes the New York Harbor AIS cohort; Section~\ref{sec:methods} the model, baselines, and training arms; and Section~\ref{sec:protocol} the pre-specified protocol and pre-registered replication. Results follow in Section~\ref{sec:results}, with discussion and conclusions in Sections~\ref{sec:discussion} and~\ref{sec:conclusions}.

\section{Related work}\label{sec:related}
\guide{$\approx$600 words, three paragraphs. Position the paper as an \emph{evaluation} of when FL helps, not a new architecture. Cite only references you have read (R4): the entries marked VERIFY in references.bib must be checked against the original source before submission.}

\textit{Short-term vessel trajectory prediction.} Kinematic models (dead reckoning, constant turn rate and velocity (CTRV), and Kalman filtering) remain standard for horizons of a few minutes \citep{barshalom2001}. Data-driven approaches based on historical AIS range from nearest-neighbour and clustering methods to recurrent and attention-based networks \citep{alizadeh2021,capobianco2021}. Recurrent encoder--decoder networks outperform linear-regression and feed-forward baselines on AIS data \citep{capobianco2021}, and Transformer networks that recast prediction as classification over a discretised position space forecast positions several hours ahead \citep{nguyen2024traisformer}. Such models are usually trained on pooled data from all vessels.

\textit{Federated learning and heterogeneity.} Federated averaging \citep{mcmahan2017} aggregates locally trained models weighted by sample count. Heterogeneous clients slow convergence and bias the global model \citep{li2020fedprox}; weighting schemes that favour poorly served clients improve fairness at some cost in average accuracy \citep{li2020qffl}, and local fine-tuning of the global model is a simple and strong personalisation baseline \citep{wang2019personalization}.

\textit{Federated learning in the maritime domain.} \citet{tritsarolis2024} compared centralised and federated long short-term memory (LSTM) forecasters on the Brest, Piraeus, and Aegean AIS datasets using final displacement error, and discussed the accuracy--privacy trade-off; \citet{zheng2024efvtp} proposed E-FVTP, a federated convolutional--recurrent model for AIS trajectories in low-bandwidth settings. These studies report errors over the whole fleet; none measures which vessels benefit, or compares against the kinematic baseline a vessel would use without the federation.

\needspace{8\baselineskip}
\section{Data}\label{sec:data}
\guide{$\approx$600 words + Table 1 + Figure 1. Enough detail to rebuild the dataset; the repository makes it exact. Report the cohort numbers from the audit (results/audit\_8wk/summary.md).}

\subsection{AIS source and study area}
\begin{figure}[!t]
\centering\includegraphics[width=0.85\textwidth]{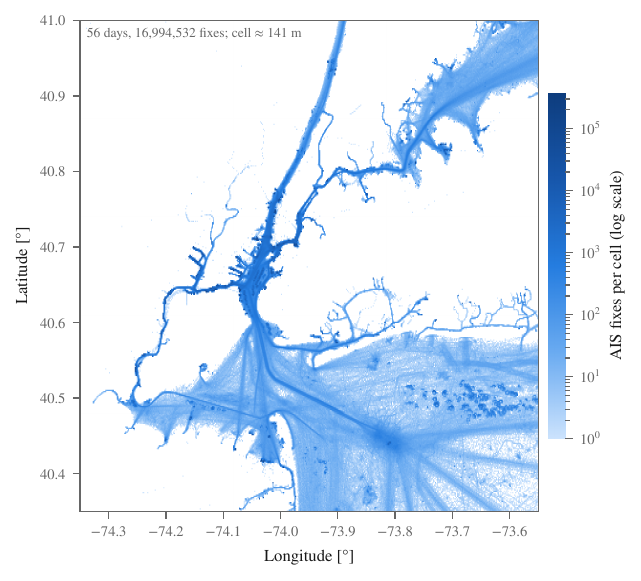}
\caption{Study area: density of AIS fixes in the New York Harbor box, 5 June to 30 July 2023 (log scale). Shipping lanes, the Upper and Lower Bay, and the Kill Van Kull appear as dense tracks.}
\label{fig:area}
\end{figure}

This study uses the National Oceanic and Atmospheric Administration (NOAA) MarineCadastre AIS daily files for 2023 \citep{noaa_ais}, which provide one position per vessel per minute. Positions inside the New York Harbor approaches (latitude 40.35--41.00\textdegree N, longitude 74.35--73.55\textdegree W; Figure~\ref{fig:area}) were retained for 5 June to 30 July 2023 (56 days): 16.99 million fixes from 3,441 vessels (Maritime Mobile Service Identity, MMSI).

\subsection{Passages, splits, and vessel groups}
A passage is a run of fixes with SOG $\geq$ 1 knot and gaps of at most 150 s, ended by at least 10 min stationary, and lasting at least 15 min. Splits are chronological and assigned by whole passage: training up to 9 July (five weeks), validation 10--16 July, test 17--30 July; passages that cross a boundary are discarded. A vessel is eligible if it has at least one training and one test passage: 969 vessels. Vessels with one to three training passages form the \emph{data-sparse} group (hereafter \emph{sparse} vessels; 192); the others form the \emph{rich} group (777). The term refers to limited local trajectory history, not to spatially sparse traffic. The median vessel has 12 training passages (interquartile range 4--46), and the 10 most active vessels hold 9\% of training windows. Table~\ref{tab:cohort} summarises the cohort. The sparse group is dominated by sailing and pleasure craft (130 of 192 vessels), addressed in sensitivity analyses.

\begin{table}[!t]
\processtable{Cohort by vessel type: eligible vessels and test windows (share of all test windows).\label{tab:cohort}}
{\small\begin{tabular}{lrrr}
\toprule
Vessel type & Vessels & Test windows & Share \\
\midrule
Passenger/ferry & 178 & 455,587 & 41.4\% \\
Towing & 138 & 320,048 & 29.1\% \\
Other & 75 & 90,442 & 8.2\% \\
Sailing/pleasure & 438 & 87,410 & 7.9\% \\
Tug & 19 & 43,500 & 4.0\% \\
High-speed craft & 4 & 33,976 & 3.1\% \\
Special craft & 35 & 30,921 & 2.8\% \\
Cargo & 38 & 20,739 & 1.9\% \\
Tanker & 16 & 10,507 & 1.0\% \\
Fishing, unknown, dredge/dive/military & 28 & 7,964 & 0.7\% \\
\midrule
Total (sparse / rich) & 969 (192 / 777) & 1,101,094 & 100\% \\
\bottomrule
\end{tabular}}{Passages of all 3,063 vessels with at least one passage: 44,056 training, 8,253 validation and 17,735 test (160 discarded at split boundaries). Windows of the 969 eligible vessels after quality control: 2,478,755 training, 496,305 validation, 1,101,094 test.}
\end{table}

\subsection{Forecast windows}
Each passage is resampled to a 60-s grid by linear interpolation of latitude and longitude and of SOG (with AIS SOG values $\geq$ 102.2 knots treated as missing), and by projecting COG onto unit-circle components $(\sin,\cos)$ before the same linear interpolation, so that COG wrap-around does not create artificial jumps when reports are irregular. A window consists of 10 one-minute steps of history and the displacement 5 min after the last step, with a stride of 1 min; windows containing a step faster than 50 knots are discarded. This gives 2,478,755 training, 496,305 validation and 1,101,094 test windows. For analysis, windows are classed as \emph{low-speed} (SOG $\leq$ 3 knots at forecast time), \emph{turning} (direction change of more than 30\textdegree\ between the last 3-min chord of the history and the last 3-min chord of the horizon), or \emph{straight}. In the test weeks, 54\% of windows are straight, 26\% turning, and 20\% low-speed.

\section{Methods}\label{sec:methods}
\guide{$\approx$1,200 words + Table 2 + Figure 2. Give the equations that define the task, the baseline, the model and the federated update. Keep the training details in a table. Explain \emph{why} CV is the right comparator for sparse vessels.}

\subsection{Task and physics baselines}
Let $\mathbf{p}_t$ be the position at forecast time $t$ in a local east--north tangent frame. The target is the displacement $\mathbf{y}=\mathbf{p}_{t+300\,\mathrm{s}}-\mathbf{p}_t$. The constant-velocity (CV) baseline extrapolates the reported SOG $v$ and COG $\chi$:
\begin{equation}
\hat{\mathbf{y}}_{\mathrm{CV}} = v \,\Delta t \,(\sin\chi,\ \cos\chi)^{\top}, \qquad \Delta t = 300\ \mathrm{s},
\label{eq:cv}
\end{equation}
falling back to five times the last one-minute step if COG is unavailable. CV needs no training data, so it is the default a sparse vessel would use. Two further training-free baselines were defined in advance of being computed, after the main results had been seen, and are reported as additional baselines. The constant turn rate and velocity (CTRV) model keeps SOG and integrates a constant turn rate $\omega$ from the initial course over ground $\chi_0$ (the AIS COG at forecast time; distinct from heading, the bow orientation, which is not used here),
\begin{equation}
\hat{\mathbf{y}}_{\mathrm{CTRV}} = \frac{v}{\omega}\left(\cos\chi_0-\cos(\chi_0+\omega\Delta t),\ \sin(\chi_0+\omega\Delta t)-\sin\chi_0\right)^{\top},
\label{eq:ctrv}
\end{equation}
where $\omega$ is the change in track direction between the two most recent non-overlapping 3-min track chords divided by 180 s, limited to 1\textdegree\,s$^{-1}$; CTRV reverts to CV when COG is unknown, SOG $\leq$ 3 knots, or a chord is shorter than 50 m. The \emph{linear-fit} baseline extrapolates the least-squares velocity through the last four positions (3 min). For the replication, the physics reference is the baseline with the lowest validation error, chosen before the test weeks are evaluated.

\subsection{Model}
All learned arms use the same model: a single-layer gated recurrent unit (GRU) \citep{cho2014} with 64 hidden units and a linear output (13,762 parameters). Inputs are expressed in a course-aligned frame: along- and cross-track components relative to the COG at forecast time (or to the last 3-min track direction when SOG $\leq$ 3 knots or COG is missing). The inputs at each step are the along- and cross-track step, SOG, and the sine and cosine of COG relative to the reference course. Absolute east--north position, channel geometry, and vessel type are deliberately omitted, so the model is \emph{location-agnostic}: it can learn generic kinematic damping and turn-rate decay, but not place-specific behaviour such as a bend in the Kill Van Kull or a ferry terminal approach. The network predicts a residual over CV,
\begin{equation}
\hat{\mathbf{y}} = \hat{\mathbf{y}}_{\mathrm{CV}} + \mathbf{R}_{\chi}^{\top} f_{\theta}(\mathbf{x}),
\label{eq:residual}
\end{equation}
where $\mathbf{R}_{\chi}$ rotates from the course-aligned frame and the output layer is initialised at zero, so every model starts exactly at CV. Training minimises the mean Euclidean final displacement error (FDE), the reported metric, with Adam \citep{kingma2015} and per-client gradient-norm clipping at 5.

\subsection{Training arms}
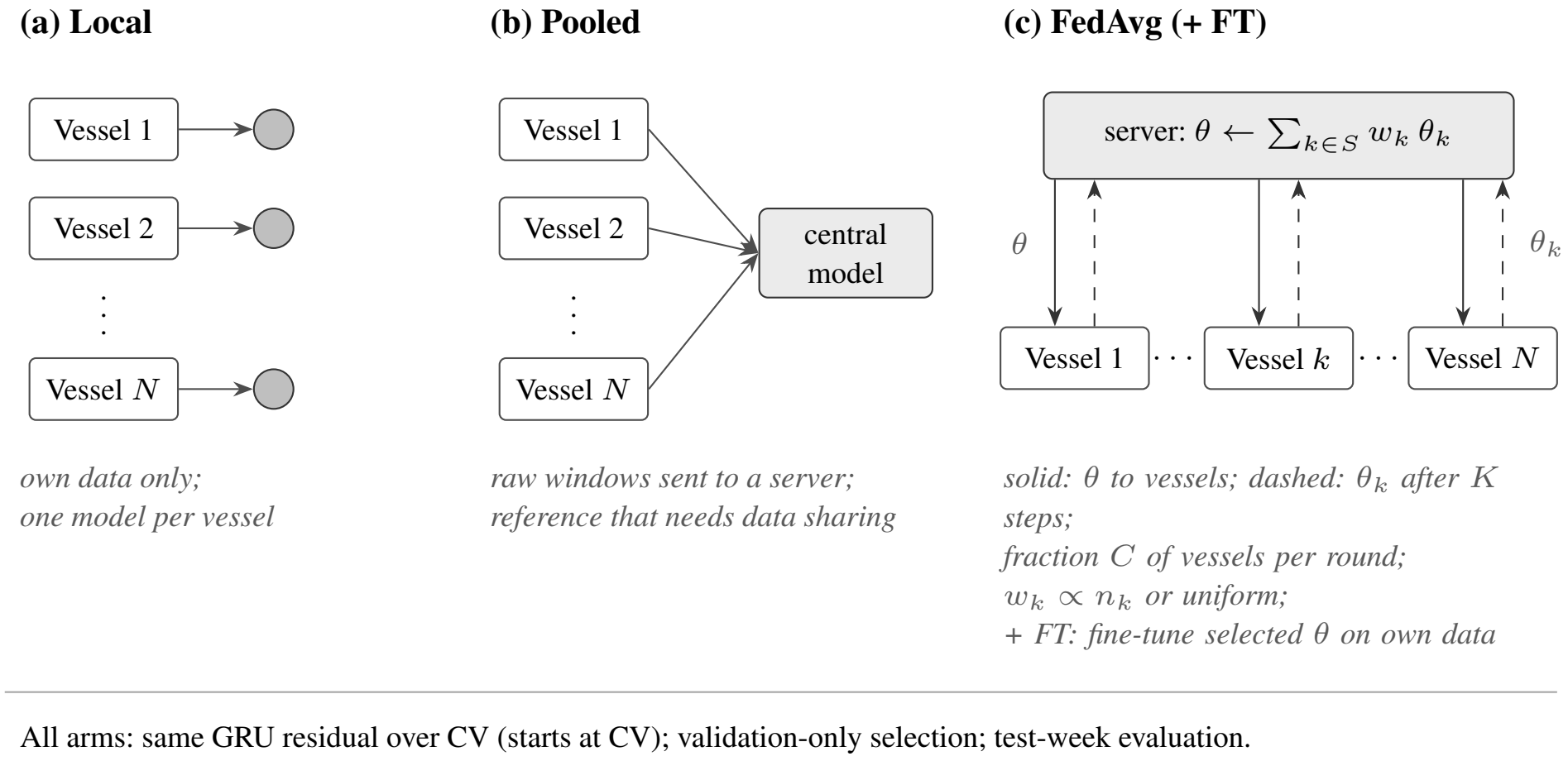
\begin{figure}[!t]
\centering\resizebox{\textwidth}{!}{
\begin{tikzpicture}[font=\scriptsize, >={Stealth[length=1.6mm]},
  ves/.style={draw=black!70, rounded corners=1.5pt, minimum width=12mm, minimum height=5mm, fill=white},
  srv/.style={draw=black!80, rounded corners=2pt, minimum width=26mm, minimum height=7mm, align=center, fill=black!8},
  mdl/.style={draw=black!80, circle, minimum size=3.2mm, inner sep=0pt, fill=black!25},
  lbl/.style={font=\scriptsize\itshape, text=black!65},
  ttl/.style={font=\footnotesize\bfseries, anchor=west}]

\node[ttl] at (-0.2,3.05) {(a) Local};
\foreach \n/\y/\t in {a1/2.2/Vessel 1, a2/1.4/Vessel 2, a3/0.1/Vessel $N$} {
  \node[ves] (\n) at (0.6,\y) {\t};
  \node[mdl, right=6mm of \n] (\n m) {};
  \draw[->, black!70] (\n) -- (\n m);
}
\node at (0.6,0.8) {$\vdots$};
\node[lbl, align=left, anchor=north west] at (-0.2,-0.4) {own data only;\\one model per vessel};

\node[ttl] at (3.6,3.05) {(b) Pooled};
\foreach \n/\y/\t in {b1/2.2/Vessel 1, b2/1.4/Vessel 2, b3/0.1/Vessel $N$} {
  \node[ves] (\n) at (4.4,\y) {\t};
}
\node at (4.4,0.8) {$\vdots$};
\node[srv, minimum width=14mm] (bs) at (6.6,1.2) {central\\model};
\foreach \n in {b1,b2,b3} \draw[->, black!70] (\n.east) -- (bs.west);
\node[lbl, align=left, anchor=north west] at (3.6,-0.4) {raw windows sent to a server;\\reference that needs data sharing};

\node[ttl] at (7.75,3.05) {(c) FedAvg (+ FT)};
\node[srv, minimum width=38mm] (cs) at (10.1,2.15) {server: $\theta \leftarrow \sum_{k\in S} w_k\,\theta_k$};
\foreach \n/\x/\t in {c1/8.45/Vessel 1, c2/10.1/Vessel $k$, c3/11.75/Vessel $N$} {
  \node[ves] (\n) at (\x,0.35) {\t};
  \draw[->, black!80] ([xshift=-1.6mm]cs.south -| \n.north) -- ([xshift=-1.6mm]\n.north);
  \draw[->, black!80, dashed] ([xshift=1.6mm]\n.north) -- ([xshift=1.6mm]cs.south -| \n.north);
}
\node at (9.27,0.35) {$\cdots$};
\node at (10.93,0.35) {$\cdots$};
\node[lbl, anchor=east] at (8.2,1.28) {$\theta$};
\node[lbl, anchor=west] at (12.0,1.28) {$\theta_k$};
\node[lbl, align=left, anchor=north west, text width=45mm] at (7.75,-0.4) {%
  solid: $\theta$ to vessels; dashed: $\theta_k$ after $K$ steps;\\%
  fraction $C$ of vessels per round;\\%
  $w_k \propto n_k$ or uniform;\\%
  + FT: fine-tune selected $\theta$ on own data};

\draw[black!35] (-0.2,-2.35) -- (12.35,-2.35);
\node[anchor=north west, font=\scriptsize] at (-0.2,-2.5) {All arms: same GRU residual over CV (starts at CV); validation-only selection; test-week evaluation.};
\path (12.55,3.2) (-0.2,-3.15);
\end{tikzpicture}}
\caption{Experimental setup. Each vessel is a client; all arms share the model of Equation~(\ref{eq:residual}) and are selected on the validation weeks only.}
\label{fig:setup}
\end{figure}

\textit{Local}: one model per vessel, trained on its own windows only. \textit{Pooled}: one model trained centrally on all training windows (a reference that requires data sharing). \textit{FedAvg}: in each round a fraction $C\in\{0.25, 0.5, 1\}$ of vessels is sampled; each performs $K$ local Adam steps from the current global model, and the server averages the returned parameters,
\begin{equation}
\theta \leftarrow \sum_{k\in S} w_k\,\theta_k, \qquad w_k = \frac{n_k}{\sum_{j\in S} n_j}\ \ \text{(sample-count)}\quad\text{or}\quad w_k=\frac{1}{|S|}\ \ \text{(uniform)},
\label{eq:fedavg}
\end{equation}
where $n_k$ is the number of training windows of vessel $k$. Sample-count weighting is the pre-specified FedAvg; uniform weighting is a pre-specified ablation. \textit{FedAvg + fine-tuning (FT)}: the selected global model is fine-tuned on each vessel's own data. Each round exchanges $2\times|S|\times 13{,}762\times 4$ bytes (download and upload of 32-bit parameters), about 110 kB per participating vessel. Table~\ref{tab:arms} lists the settings and Figure~\ref{fig:setup} shows the setup.

\begin{table}[!t]
\processtable{Training arms, selection rules, and frozen hyper-parameters (selected on validation with seed 0).\label{tab:arms}}
{\small\begin{tabular}{p{2.2cm}p{4.6cm}p{4.6cm}}
\toprule
Arm & Training & Selection (validation only) \\
\midrule
CV & none & --- \\
Local & own data; Adam lr $3\times10^{-4}$, batch 64 & per vessel, best checkpoint incl.\ CV; vessels without validation windows: best common round \\
Pooled & all data; lr $10^{-3}$, 50 steps $\times$ 1024 per round, up to 3,000 rounds & best round \\
FedAvg ($C$ = 0.25, 0.5, 1) & lr $10^{-2}$, $K=10$ local steps, batch 64; $T{=}1000$ rounds & best round within $T$ (fixed) or $T/C$ (equal client updates) \\
FedAvg uniform & as FedAvg, $w_k = 1/|S|$ & as FedAvg \\
FedAvg + FT & 300 local Adam steps (30 checkpoints $\times$ 10 steps), lr $3\times10^{-4}$ & per vessel, best checkpoint incl.\ the selected global model \\
\bottomrule
\end{tabular}}{Fine-tuning is local only: 300 Adam steps on the vessel's own windows, with early stopping every 10 steps against that vessel's validation windows (or the common best round when it has none); it is not 30 federated communication rounds. Checkpoint 0 for Local is CV; for FedAvg + FT it is the selected global FedAvg model.}
\end{table}

\subsection{Implementation and computation}
All vessels of a round are trained in parallel as stacked parameter tensors with batched matrix products. Because Adam and the per-client gradient clipping act element-wise and per client, this is mathematically identical to training each vessel separately; the replication package verifies this numerically, together with the property that the zero-initialised model reproduces CV exactly. In FedAvg, each selected vessel starts every round from the current global model with a fresh Adam optimiser and draws mini-batches of 64 of its own training windows. Input features are normalised with training-split statistics, which in deployment would require one secure-aggregation round. All numerical results are produced by deterministic scripts in the replication package; generative-AI assistance with coding is declared in the Use of generative AI statement. The 31 final runs took 1 h 50 min on four NVIDIA L4 graphics processing units (GPUs): about 12--14 min per FedAvg run, 26 min per pooled run, and 6 min per Local run.

\subsection{Model selection}
All selection uses validation data. Pooled and FedAvg models are evaluated every 10 rounds and the round with the lowest vessel-equal validation error is kept; round 0 (the CV-initialised model) is a candidate. For FedAvg the study reports two budgets: the best round within $T$ rounds (\emph{fixed rounds}) and within $T/C$ rounds (\emph{equal cumulative client updates}). For Local, each of the 603 vessels with validation windows keeps its own best checkpoint (checkpoint 0 is CV, by zero output initialisation); for FedAvg + FT the same early-stopping rule applies, but checkpoint 0 is the selected global FedAvg model rather than CV. The other 366 vessels use the round that is best on average.

\section{Experimental protocol and analysis}\label{sec:protocol}
\guide{$\approx$700 words. This section is a strength: say what was fixed in advance, what changed and when, and disclose the smoke-test exposure plainly. Point to the public decision log and the replication pre-registration with its date and git tag.}

\subsection{Stage~1 pre-specification and disclosure}\label{sec:disclosure}
The study is organised as a two-stage design. In Stage~1 (primary study; 5~June to 30~July 2023), data, model, arms, selection rules, hyper-parameter grid, estimands, co-primary contrasts, and the operational decision rule were fixed in a written protocol before any result of the final pipeline on the test split was seen. Hyper-parameters were tuned on the validation split with seed~0 over a grid of learning rates (and local steps for FedAvg). The grid was extended twice, by dated amendments, because the optimum lay at its edge or the best round lay at the end of the budget; after the second extension the selection was frozen by prior commitment. Final runs used seeds 1--5. The protocol, its amendments, and a log of every decision (what was decided, why, and what had been seen) are public in the replication package (see the Data and code availability statement).

During early development, a preliminary diagnostic of an earlier pipeline printed test-split errors for four arms; the subsequent redesign (course-aligned frame, residual initialisation, Euclidean loss, per-vessel early stopping) was partly motivated by those results. Statistics of the CV baseline over all windows, including test windows, were also seen when the baseline was chosen. All later Stage~1 selection used validation data only. That early exposure is disclosed here; it is the reason Stage~2 was registered as a strictly confirmatory replication on completely untouched weeks (Section~\ref{sec:replication-design}).

\subsection{Estimands, decision rule, and statistical inference}\label{sec:estimands}
Let $e_i^{(a)}$ denote the mean 5-min final displacement error (FDE) of vessel $i$ under arm $a$, averaged over its $N_i^{\mathrm{test}}$ test windows and five random seeds ($1$--$5$). For any subset of vessels $\mathcal{V}$ and two arms $a$ and $b$, two paired estimands are defined: the \emph{vessel-equal} mean difference and the \emph{forecast-equal} (window-weighted) mean difference,
\begin{equation}
\Delta_{\mathcal{V}}^{\mathrm{vessel}}(a,b)
  = \frac{1}{\lvert\mathcal{V}\rvert}\sum_{i\in\mathcal{V}}\bigl(e_i^{(a)}-e_i^{(b)}\bigr),
\qquad
\Delta_{\mathcal{V}}^{\mathrm{forecast}}(a,b)
  = \frac{\sum_{i\in\mathcal{V}} N_i^{\mathrm{test}}\bigl(e_i^{(a)}-e_i^{(b)}\bigr)}{\sum_{i\in\mathcal{V}} N_i^{\mathrm{test}}}.
\label{eq:estimands}
\end{equation}
Negative values favour arm $a$.

\textit{Co-primary contrasts and operational decision rule (Stage~1).}
For data-sparse vessels ($\mathcal{V}=\mathcal{V}_{\mathrm{sparse}}$), operational benefit of standard federated averaging requires a conjunctive criterion: FedAvg must outperform both local training, $\Delta_{\mathrm{sparse}}^{\mathrm{vessel}}(\mathrm{FedAvg},\mathrm{Local})<0$, and constant-velocity extrapolation, $\Delta_{\mathrm{sparse}}^{\mathrm{vessel}}(\mathrm{FedAvg},\mathrm{CV})<0$. A gain over Local alone that does not also improve upon CV does not establish an operational case for FL. Secondary outcomes cover rich vessels, uniform weighting, personalisation (FT), motion categories, and communication volume; analyses introduced after inspecting Stage~1 results are labelled post hoc and treated as descriptive.

\textit{Uncertainty quantification.}
Because consecutive 1-min stride windows within a vessel are temporally correlated, all 95\% confidence intervals (including those for forecast-equal estimands) are computed by vessel-level cluster bootstrapping ($B=10{,}000$ resamples of vessels with replacement, retaining all test windows of each sampled vessel) \citep{efron1993}. The share of vessels improved is also reported.
\FloatBarrier

\subsection{Pre-registered confirmatory replication}\label{sec:replication-design}
Because Stage~1 involved minor early-development exposure to test-split diagnostics (Section~5.1), a strictly confirmatory Stage~2 replication was pre-registered on eight subsequent, previously unseen weeks (7~August to 1~October 2023; training to 10~September, validation 11--17~September, test 18~September to 1~October) using the identical geographic bounds, cohort definitions, code, and frozen hyper-parameters with no retuning. The registration document, analysis script, and configuration were frozen as a tagged commit (\texttt{prereg-r1}) on 30~November 2026 before any Stage~2 data were downloaded. The kinematic reference $P\in\{\mathrm{CV},\mathrm{CTRV},\mathrm{linear\ fit}\}$ was selected solely by lowest validation error prior to test evaluation.

Four directional confirmatory tests (H1--H4) were registered as formal null ($H_{0,m}$) versus alternative ($H_{1,m}$) pairs (Table~\ref{tab:hypotheses}). H1 tests the standard superiority claim that sample-count FedAvg outperforms kinematics for sparse vessels ($H_{1,1}:\Delta_1<0$); based on Stage~1, failure to reject $H_{0,1}$ was the expected replication outcome, whereas H2--H4 were expected to reject their respective nulls. Under the registered decision criterion, a directional alternative $H_{1,m}$ is declared supported if its two-sided 95\% vessel-cluster bootstrap percentile interval lies strictly in the alternative region (equivalent to an unadjusted one-sided test at $\alpha=0.025$). To control the family-wise error rate across the four tests, one-sided bootstrap $p$-values are also adjusted by the Holm--Bonferroni procedure with $\alpha_{\mathrm{FWER}}=0.025$, matching the one-sided interval tail. Measured estimates appear with the Stage~2 results in Section~\ref{sec:replication}.

\begin{table}[!htbp]
\processtable{Pre-registered confirmatory tests H1--H4: estimands, null and alternative hypotheses, and Stage~1 expectation for the replication. Uniform $=$ FedAvg 100\% with uniform client weights. Negative $\Delta$ favours the first-named arm.\label{tab:hypotheses}}
{\footnotesize\setlength{\tabcolsep}{3pt}\begin{tabular}{clll}
\toprule
ID & Estimand ($\Delta_m$) & Null ($H_{0,m}$) / alternative ($H_{1,m}$) & Stage~1 expectation \\
\midrule
H1 & $\Delta_{\mathrm{sparse}}^{\mathrm{vessel}}(\textrm{FedAvg 25\%},\,P)$ & $\Delta_1\geq 0$ / $\Delta_1<0$ (FedAvg outperforms $P$) & Do not reject $H_{0,1}$ \\
H2 & $\Delta_{\mathrm{sparse}}^{\mathrm{vessel}}(\textrm{Uniform},\,P)$ & $\Delta_2\geq 0$ / $\Delta_2<0$ (Uniform outperforms $P$) & Reject $H_{0,2}$ \\
H3 & $\Delta_{\mathrm{all}}^{\mathrm{forecast}}(\textrm{Uniform},\,\textrm{FedAvg 100\%})$ & $\Delta_3\leq 0$ / $\Delta_3>0$ (Uniform worse per forecast) & Reject $H_{0,3}$ \\
H4 & $\Delta_{\mathrm{all}}^{\mathrm{vessel}}(\textrm{FedAvg 25\% + FT},\,\textrm{Local})$ & $\Delta_4\geq 0$ / $\Delta_4<0$ (FT outperforms Local) & Reject $H_{0,4}$ \\
\bottomrule
\end{tabular}}{}
\end{table}
\FloatBarrier

\section{Results}\label{sec:results}
\guide{$\approx$1,500 words + Tables 3--4 + Figures 3--6. Order: baselines/primary $\rightarrow$ weighting/personalisation $\rightarrow$ mechanisms $\rightarrow$ motion/tails $\rightarrow$ replication. Report effect, interval and share of vessels improved. Keep interpretation for the Discussion.}

\subsection{Baselines and primary sparse-vessel results}
Over the test weeks, CV has a vessel-equal mean error of 463.0 m (sparse 429.3 m, rich 471.3 m). Error is dominated by manoeuvres: 316.0 m on straight windows against 891.5 m on turning windows. Neither alternative baseline improved on CV: CTRV had a mean error of 573.1 m and the linear fit 585.8 m (validation: 620.5 and 645.4 m against 502.0 m for CV). CTRV was worse than CV even on turning windows (921.1 m), because turns in the harbour rarely persist over the 5-min horizon, and on straight windows extrapolating a recent turn added error (506.3 m); on low-speed windows it coincides with CV by construction. CV is therefore the reference used throughout.

\begin{figure}[!t]
\centering\includegraphics[width=0.95\textwidth]{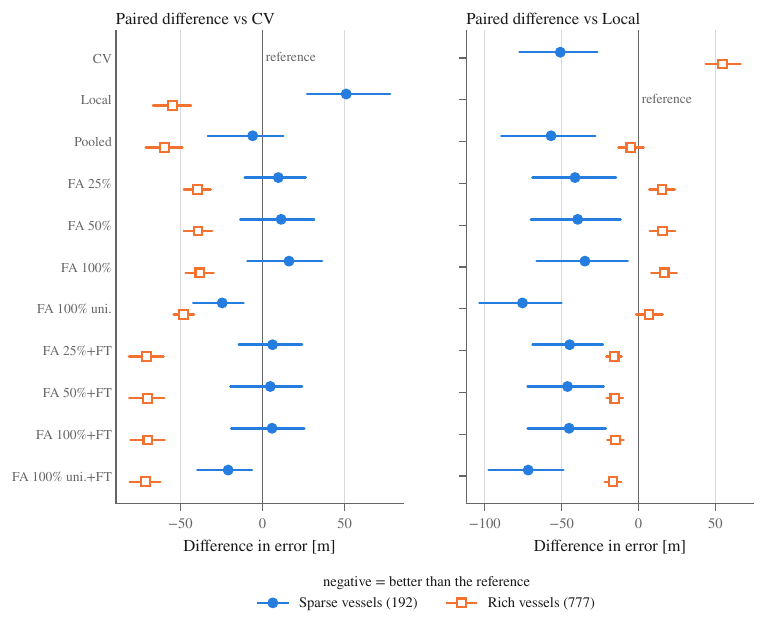}
\caption{Paired differences in test error [m] relative to CV (left) and Local (right), for sparse and rich vessels. Points: vessel-equal mean over five seeds; bars: 95\% vessel-bootstrap intervals. Negative values favour the arm. Axis labels use FA = FedAvg and uni.\ = uniform. CTRV and linear fit, both worse than CV, are listed in Table~\ref{tab:main}.}
\label{fig:forest}
\end{figure}

Table~\ref{tab:main} and Figure~\ref{fig:forest} give the main results. For sparse vessels, FedAvg reduced the error relative to Local by 41.3 m at 25\% participation (95\% confidence interval (CI) 14.7--69.0 m) and by 34.9 m at full participation (7.0--66.3 m). Relative to CV, however, the same models were 9.6 m (95\% CI $-$10.8 to +26.3 m) and 16.1 m ($-$9.2 to +36.2 m) worse, and improved only 44--45\% of sparse vessels. \textbf{The co-primary decision rule is therefore not met.} Pooled training did not outperform CV for sparse vessels either ($-$6.0 m, $-$33.3 to +12.6 m). Local models were 50.9 m worse than CV for sparse vessels (27.1--77.6 m), but 54.7 m better for rich vessels.

\begin{table}[!t]
\processtable{Test error at +5 min [m], vessel-equal, mean of five seeds (fixed-round selection), and paired difference versus CV for sparse vessels with 95\% vessel-bootstrap interval.\label{tab:main}}
{\small\begin{tabular}{lrrrrc}
\toprule
Arm & All & Sparse & Rich & Turning & Sparse vs CV [95\% CI] \\
\midrule
CV & 463.0 & 429.3 & 471.3 & 891.5 & --- \\
CTRV$^{\dagger}$ & 573.1 & 540.8 & 581.1 & 921.1 & +111.6 [+91.5, +133.4] \\
Linear fit$^{\dagger}$ & 585.8 & 536.2 & 598.1 & 1171.1 & +106.9 [+80.5, +129.6] \\
Local & 429.2 & 480.2 & 416.6 & 742.4 & +50.9 [+27.1, +77.6] \\
Pooled & 413.9 & 423.2 & 411.6 & 707.7 & $-$6.0 [$-$33.3, +12.6] \\
FedAvg 25\% & 433.2 & 438.9 & 431.8 & 724.2 & +9.6 [$-$10.8, +26.3] \\
FedAvg 50\% & 433.8 & 440.6 & 432.1 & 719.3 & +11.3 [$-$13.5, +31.4] \\
FedAvg 100\% & 435.6 & 445.3 & 433.2 & 717.0 & +16.1 [$-$9.2, +36.2] \\
FedAvg 100\% uniform & 419.7 & 404.7 & 423.4 & 719.4 & $-$24.5 [$-$42.2, $-$11.5] \\
FedAvg 25\% + FT & 407.6 & 435.4 & 400.8 & 685.1 & +6.1 [$-$14.4, +24.0] \\
FedAvg 100\% uniform + FT & 401.7 & 408.4 & 400.0 & 679.9 & $-$20.9 [$-$39.7, $-$6.4] \\
\bottomrule
\end{tabular}}{Seed standard deviations 0.3--2.7 m. Equal-update selection gives the same conclusions (Appendix). $^{\dagger}$Training-free baselines added after the main results; definitions fixed before they were computed.}
\end{table}

\subsection{Client weighting, personalisation, and communication}
\begin{figure}[!t]
\centering\includegraphics[width=\textwidth]{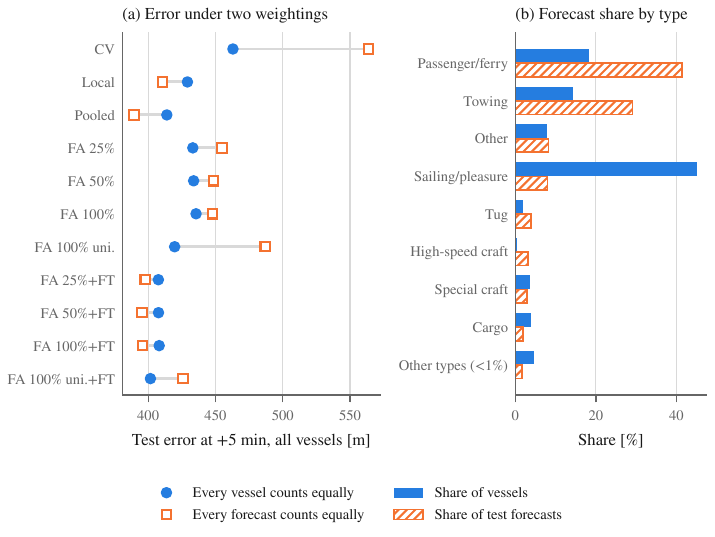}
\caption{The weighting trade-off (post hoc). (a) Test error of each arm when every vessel counts equally (filled circles) and when every forecast counts equally (open squares). (b) Share of vessels and of test forecasts by vessel type.}
\label{fig:tradeoff}
\end{figure}

Weighting vessels equally rather than by data volume improved the shared model for sparse vessels by 40.6 m relative to sample-count weighting (95\% CI 28.9--52.4 m; 88\% of sparse vessels improved) and outperformed pooled training for them ($-$18.5 m, $-$28.0 to $-$6.7 m). The cost falls on high-traffic vessels. Ferries and towing vessels produce 70\% of all test forecasts but are a third of the vessels (Table~\ref{tab:cohort}). When every forecast rather than every vessel is weighted equally (post hoc), uniform weighting is 39.1 m worse than sample-count weighting (95\% CI +27.0 to +51.4 m) and the worst learned arm overall (Figure~\ref{fig:tradeoff}); this cost was registered as confirmatory test H3 (Table~\ref{tab:hypotheses}) and confirmed in the replication (+38.7 m; Table~\ref{tab:replication}). The primary conclusion does not depend on this choice: per forecast, sample-weighted FedAvg was again not better than CV for sparse vessels (+4.1 m at 25\% participation, $-$1.5 to +11.0 m).

Fine-tuning the federated model on each vessel's data reduced the error relative to Local by 21.6 m across all vessels (95\% CI 15.6--27.8 m; 73\% of vessels improved), and by 15.9 m for rich vessels. Relative to pooled training, FedAvg 25\% + FT was 6.3 m better per vessel (1.8--10.7 m) and not detectably different per forecast (+8.3 m, $-$1.4 to +17.9 m; post hoc). Fine-tuning did not help sparse vessels ($-$3.5 m, $-$12.3 to +5.6 m). Combining uniform weighting with fine-tuning nearly resolves the fairness--accuracy tension: FedAvg 100\% uniform + FT is the strongest arm overall (401.7 m vessel-equal; Table~\ref{tab:main}), outperforms CV for sparse vessels ($-$20.9 m, $-$39.7 to $-$6.4 m), matches or outperforms pooled training for rich vessels (400.0 m against 411.6 m for Pooled), and has the lowest turning-window error (679.9 m). Under per-forecast weighting a modest gap versus FedAvg 25\% + FT remains (about 25 m; Figure~\ref{fig:tradeoff}a), driven mainly by high-speed craft and ferries (Table~\ref{tab:A2}). This study did not evaluate uniform weighting at 25\% participation with fine-tuning; that combination is a natural extension.

\begin{figure}[!t]
\centering\includegraphics[width=\textwidth]{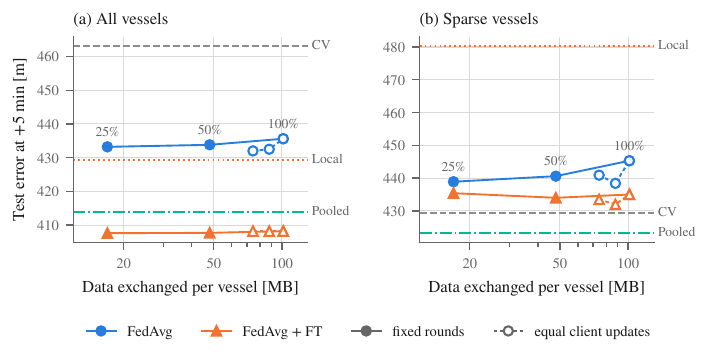}
\caption{Data exchanged per vessel (log scale) versus test error for FedAvg and FedAvg + FT at 25\%, 50\%, and 100\% participation, for all vessels (a) and sparse vessels (b). Filled markers and solid lines: fixed number of rounds; open markers and dashed lines: equal cumulative client updates. Horizontal lines: CV, Local, and Pooled.}
\label{fig:comm}
\end{figure}

Participation of 25\%, 50\%, and 100\% gave overall errors within 2.4 m of each other (sparse vessels: within 6.4 m, lowest at 25\%; Table~\ref{tab:main}); under equal cumulative client updates the conclusions were unchanged. At the selected rounds, 25\% participation exchanged 16.4 GB in total (about 17 MB per vessel) against 98.1 GB at 100\% (about 101 MB per vessel) (Figure~\ref{fig:comm}).

\subsection{Mechanisms and sensitivity analyses}
Selecting FedAvg within the same number of cumulative client updates instead of the same number of rounds left every conclusion unchanged (Table~\ref{tab:A1}). For sparse vessels, FedAvg at 25\% participation was again not better than CV (+11.6 m, $-$14.0 to +31.7 m) while uniform weighting was ($-$24.5 m, $-$42.3 to $-$11.5 m); the larger budget raised the data exchanged at 25\% participation from 16.4 to 72.2 GB without improving accuracy. Excluding sailing and pleasure craft, the pre-specified sensitivity analysis (531 vessels, 62 of them sparse; Table~\ref{tab:A3}) still found that FedAvg at 25\% outperformed Local for sparse vessels ($-$19.1 m, $-$39.1 to $-$0.5 m), as did uniform weighting ($-$30.5 m) and fine-tuning ($-$30.0 m); for rich vessels, FedAvg without fine-tuning remained worse than Local (+28.0 m) and with fine-tuning better ($-$12.8 m, $-$18.9 to $-$6.8 m). Adding the post-hoc comparison against CV for those 62 non-leisure sparse vessels changes the picture relative to the all-sparse headline: standard FedAvg at 25\% was $-$10.3 m versus CV (95\% CI $-$22.8 to +0.6 m; interval includes zero), pooled training was $-$11.8 m ($-$20.7 to $-$3.4 m), and fine-tuned or uniform arms were clearly below CV (FedAvg 25\% + FT $-$21.2 m, $-$37.4 to $-$6.3 m; uniform + FT $-$28.2 m, $-$40.8 to $-$17.2 m). The fleet-wide null result of sample-weighted FedAvg against CV for sparse vessels is therefore driven largely by sailing and pleasure craft; for sparse commercial and other non-leisure vessels the shared model is competitive with CV, and personalisation, uniform weighting, and pooled training outperform it. By vessel type (Table~\ref{tab:A2}), the largest cost of standard FedAvg relative to the vessels' own models fell on passenger ferries (+69.5 m, 178 vessels) and on the four high-speed craft (+91.8 m); fine-tuning removed it for ferries ($-$12.6 m) and high-speed craft ($-$18.8 m), and every arm, CV included, improved on Local for sailing and pleasure craft.

Of the 192 sparse vessels, 130 had no validation windows, so their local models could not be stopped early on their own data (post hoc). FedAvg's advantage over Local came almost entirely from these vessels ($-$60.7 m, 95\% CI $-$100.8 to $-$24.0 m, versus $-$0.7 m, $-$25.7 to +23.7 m, for the 62 sparse vessels with validation windows), as did Local's deficit relative to CV (+71.5 m versus +7.8 m). The group without validation windows overlaps heavily with sailing and pleasure craft, so the two explanations cannot be separated in these data. In an onboard deployment a vessel would not need a separate calendar week for early stopping: it could hold out an internal fraction of its own passages or apply stronger regularisation, so part of the Local deficit reflects the chronological split rather than an unavoidable limit of local training.

\begin{figure}[!t]
\centering\includegraphics[width=\textwidth]{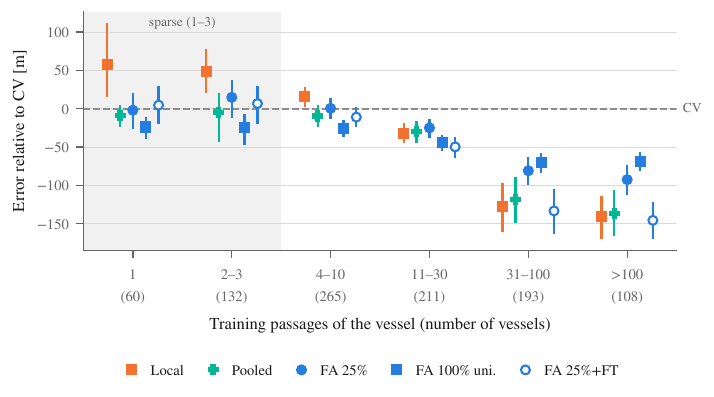}
\caption{Test error relative to CV by the vessel's number of training passages (post hoc; number of vessels in brackets). Points: vessel-equal mean of the per-vessel difference, averaged over five seeds; bars: 95\% vessel-bootstrap intervals. The shaded groups form the sparse cohort.}
\label{fig:history}
\end{figure}

Grouping vessels by their number of training passages shows where each approach pays off (Figure~\ref{fig:history}; post hoc). With a single passage, Local was 57.2 m worse than CV (95\% CI 14.7--112.0 m; 60 vessels), and with two or three passages 48.1 m worse; standard FedAvg stayed within 15 m of CV with intervals that include zero, and fine-tuning added nothing. Uniform-weight FedAvg was the only arm whose interval lay below CV in every group, by 24--26 m for vessels with up to ten passages; pooled training was also below CV on average, but not detectably so below 11 passages. From 11 passages upwards every learned arm outperformed CV. Fine-tuned FedAvg moved below CV from the 4--10-passage bin ($-$10.9 m) and further at 11--30 passages ($-$49.7 m), overtaking the shared sample-count models in those bins; above 30 passages it ($-$133.2 and $-$145.5 m) and Local ($-$128.0 and $-$140.4 m) gained most relative to CV, while uniform FedAvg gained least ($-$70.3 and $-$68.8 m).

\subsection{Motion regimes and tail error}
\begin{figure}[!t]
\centering\includegraphics[width=0.95\textwidth]{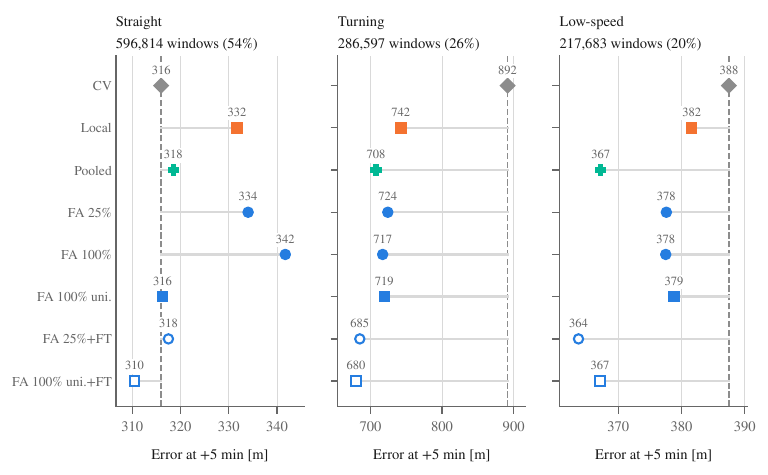}
\caption{Test error by motion category for each arm (vessel-equal, mean of five seeds). Dashed line: CV. Low-speed: SOG $\leq$ 3 knots; turning: course change $>$ 30\textdegree\ between 3-min chords. Filled markers: models without fine-tuning; open markers: with fine-tuning; grey: CV. The other physics baselines (CTRV, linear fit) are reported in Table~\ref{tab:main}.}
\label{fig:motion}
\end{figure}

All learned arms improved on CV for turning windows, by 149--212 m (Table~\ref{tab:main}; Figure~\ref{fig:motion}), while on straight windows no arm improved on CV (316.0 m) by more than 6 m: uniform FedAvg + FT reached 310.5 m; uniform FedAvg, pooled training, and FedAvg + FT stayed within 4 m of CV (316.3--320.0 m); and Local (331.7 m) and FedAvg without fine-tuning (334.0--341.7 m) were worse.

Mean FDE can hide rare large misses (post hoc). Across vessels, the 90th and 95th percentiles of vessel-mean FDE for CV were 1,117 m and 1,300 m; for FedAvg 25\% they were 998 m and 1,205 m; for uniform + FT, 933 m and 1,135 m. On turning windows the same vessel-level construction (percentiles across vessels of each vessel's mean turning-window FDE) yields a larger upper tail (CV: p90 1,725 m, p95 2,008 m; uniform + FT: 1,380 m and 1,631 m). Learned arms therefore shrink both the mean and the upper quantiles relative to CV, but even the best learned model retains turning-window 95th-percentile vessel-mean errors above 1.6 km. Neither learned nor kinematic 5-min forecasts should be used for safety-critical decisions without safety margins, uncertainty bounds, or operator oversight. Window-level along-track versus cross-track residuals were not archived for this study; the course-aligned model already predicts in that frame.

\subsection{Pre-registered replication on untouched weeks}\label{sec:replication}
Of the 794 eligible vessels in the replication period (7 August to 1 October 2023), two sparse vessels each retained a single test window in the cohort audit that was discarded by the 50-knot quality filter, leaving 792 vessels (112 sparse, 680 rich) and 3.9 million windows. All 56 days were available, the 21 correctness checks passed, and there was no deviation from the registration. CV again had the lowest validation error among the physics baselines (503.7 m against 618.4 m for CTRV and 634.5 m for the linear fit) and was therefore the reference $P$.

Table~\ref{tab:replication} reports the registered estimands of Table~\ref{tab:hypotheses} with Stage~1 and Stage~2 estimates, intervals, and Holm-adjusted one-sided bootstrap $p$-values under the decision rule of Section~\ref{sec:replication-design}. As expected from Stage~1, H1 was not supported: the replication failed to reject $H_{0,1}$ (+5.4 m, 95\% CI $-$9.7 to +23.1 m; Holm $p=0.731$), reproducing the original null of sample-count FedAvg against CV for sparse vessels rather than contradicting it. Failure to reject $H_{0,1}$ is absence of evidence for superiority, not a formal proof of equivalence. H2 ($-$20.4 m, $-$32.1 to $-$8.7 m), H3 (+38.7 m, +27.6 to +50.0 m), and H4 ($-$21.5 m, $-$28.2 to $-$15.2 m) were supported, matching their Stage~1 expectations.

\begin{figure}[!t]
\centering\includegraphics[width=\textwidth]{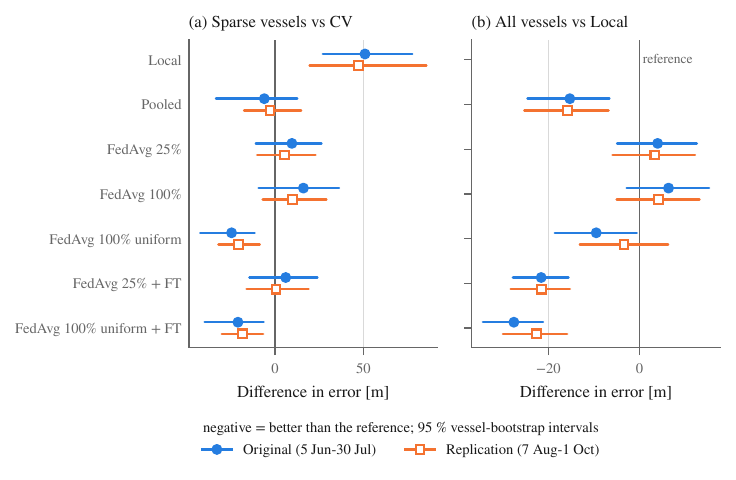}
\caption{Original study (5 June to 30 July 2023) and pre-registered replication (7 August to 1 October 2023): paired differences in test error for sparse vessels relative to CV (a) and for all vessels relative to Local (b). Points: vessel-equal means over five seeds; bars: 95\% vessel-bootstrap intervals.}
\label{fig:replication}
\end{figure}

Beyond the registered tests, the effects were close to the original ones in size (Figure~\ref{fig:replication}). FedAvg at 25\% participation improved on Local for sparse vessels by 41.8 m (original 41.3 m), Local was 47.2 m worse than CV for them (original 50.9 m), and pooled training again did not outperform CV ($-$2.8 m, $-$17.4 to +14.8 m).

\begin{table}[!t]
\processtable{Stage~2 outcomes for the pre-registered tests of Table~\ref{tab:hypotheses}: estimate [m] and 95\% vessel-cluster bootstrap interval in Stage~1 (original) and Stage~2 (7 Aug--1 Oct 2023), Holm-adjusted one-sided $p$ ($\alpha_{\mathrm{FWER}}=0.025$), and whether $H_{1,m}$ is supported by the registered interval rule (Section~\ref{sec:replication-design}). Uniform = FedAvg 100\% with uniform client weights. Physics reference chosen on validation: CV. The original column comes from the registered analysis script on the Stage~1 runs; its bootstrap resamples differ from those of Table~\ref{tab:main}, so interval limits differ by up to 0.6 m while the estimates are identical. For H1, ``no'' means failure to reject $H_{0,1}$, the expected Stage~1 replication outcome.\label{tab:replication}}
{\footnotesize\setlength{\tabcolsep}{2.5pt}\begin{tabular}{llllllc}
\toprule
& Contrast & Vessels & Original & Replication & Holm $p$ & Supported \\
\midrule
H1 & FedAvg 25\% $-$ CV & sparse & +9.6 [$-$10.5, +26.5] & +5.4 [$-$9.7, +23.1] & 0.731 & no \\
H2 & Uniform $-$ CV & sparse & $-$24.5 [$-$41.6, $-$11.5] & $-$20.4 [$-$32.1, $-$8.7] & 0.001 & yes \\
H3 & Uniform $-$ FedAvg 100\% & all & +39.1 [+27.0, +51.4] & +38.7 [+27.6, +50.0] & $<$0.001 & yes \\
H4 & FedAvg 25\% + FT $-$ Local & all & $-$21.6 [$-$27.7, $-$15.6] & $-$21.5 [$-$28.2, $-$15.2] & $<$0.001 & yes \\
\bottomrule
\end{tabular}}{}
\end{table}

\section{Discussion}\label{sec:discussion}
\guide{$\approx$900 words. (1) What the primary result means for navigation practice; (2) the weighting trade-off as a governance choice; (3) deployment (bytes, participation, model size); (4) limitations --- state them before reviewers do. No new results here; keep post-hoc findings framed as hypotheses.}

\textit{Implications for navigation.} For sparse vessels, a kinematic baseline remains the safe default under sample-count FedAvg: that arm did not improve on CV in the pre-specified sparse cohort, and neither did a centrally trained model. The apparent advantage of FL over local training for these vessels is explained mainly by weak local models that could not be stopped early, rather than by knowledge transferred from other vessels. Scoping the claim more tightly (Table~\ref{tab:A3}), the null against CV is driven mainly by sailing and pleasure craft; for the 62 sparse non-leisure vessels, pooled training and personalised federated arms outperform CV, and fine-tuning already helps on only one to three passages (FedAvg 25\% + FT $-$21.2 m versus CV, against $-$10.3 m without FT). Across the full sparse cohort that personalisation gain is masked by sailing and pleasure craft, most of which lack validation windows. Learned models help most where kinematics fail, particularly during turns, and for vessels with enough data to personalise. Constant velocity was also a stronger reference than constant-turn-rate or linear-fit extrapolation, so a learned model must outperform the simplest kinematics to be useful. Read by amount of history (Figure~\ref{fig:history}), the results suggest a simple rule, to be tested prospectively: below about ten passages, a vessel is best served by a shared model weighted per vessel (or by uniform weighting plus fine-tuning), or by CV; between 11 and 30 passages, federated fine-tuning outperforms Local; and above 30 passages, Local matches fine-tuning. The registered Stage~2 tests reproduced the Stage~1 pattern for H1--H4, so those fleet, weighting, and fine-tuning findings are not an artefact of one period or of choices made after the original results were seen.

\textit{What the pre-specified design adds.} Without a comparison against CV fixed in advance, the 35--41 m gain of FedAvg over Local for sparse vessels would read as a success of federation. Fixing the reference and the decision rule before the results, and reporting effects per vessel with paired intervals, shows that this gain largely repairs local models that could not be stopped early, and that the shared model still does not outperform the simplest kinematics for these vessels.

\textit{Fleet-level versus vessel-level trade-offs.} The client weighting is not a technical detail. Weighting by data volume produces a model that serves the forecasts that dominate traffic (ferries, towing); weighting vessels equally serves the many vessels with limited local trajectory history but degrades the busiest ones. Combining uniform weighting with per-vessel fine-tuning largely recovers fleet-wide accuracy while keeping the sparse-vessel gain, so the fairness--accuracy trade-off need not be binary. Which weighting is preferable still depends on the application (a VTS centre concerned with every forecast, or a service that must work for every vessel) and should be decided explicitly, in line with fairness-aware FL \citep{li2020qffl}.

\textit{Deployment.} From a computational standpoint, the model is lightweight (13,762 parameters, approximately 55 kB), and ten local steps of batch size 64 require negligible central processing unit (CPU) time and energy. Training therefore requires no specialised onboard accelerator and can run on an existing bridge computer, a maritime edge gateway, a navigation tablet or smartphone for smaller craft, or a fleet operator's shore server when data remain within company boundaries. In terms of communication, each participating vessel exchanges about 110 kB per round, and 25\% participation matched full participation at roughly one-sixth of the traffic (about 17 MB per vessel over the five training weeks). Operational deployment would still need to accommodate intermittent vessel availability and ship--shore connectivity (such as synchronising opportunistically over harbour cellular links or satellite channels); asynchronous aggregation would further reduce the effective weight of sparse visiting craft under sample-count FedAvg, and those constraints lie outside the scope of this evaluation.

\textit{Limitations.} The study covers one harbour, two consecutive summer periods, and a 5-min horizon. AIS is used as a proxy for private onboard data. One small, location-agnostic residual model was used for every arm (without absolute position, electronic navigational chart (ENC) features, or vessel type), so the results bound what kinematic FL can achieve without spatial conditioning; spatially aware transfer to visiting craft remains open. The study used plain FedAvg with fine-tuning and two weightings, not more recent FL algorithms. The pooled training budget reached its best validation error at the final round (3,000 of 3,000; Table~\ref{tab:A4}), so it may not have fully plateaued; the grid was frozen by prior commitment to avoid test-set peeking. Several secondary findings are post hoc. Test-split errors of an earlier pipeline were seen during development (Section~\ref{sec:disclosure}).

\section{Conclusions}\label{sec:conclusions}
\guide{$\approx$200 words: three sentences of answer and one of implication. Required section.}

Federated averaging with sample-count weighting did not help the pre-specified sparse cohort beyond constant-velocity extrapolation, although it outperformed models trained on their own data; the null against CV is largely driven by sailing and pleasure craft, whereas for the 62 sparse non-leisure vessels uniform weighting, pooled training, and personalised federated arms outperform CV. Weighting vessels equally made the shared model useful for sparse vessels at a cost to high-traffic vessels, and combining uniform weighting with per-vessel fine-tuning largely resolved that trade-off. Across the full cohort, the benefit of personalisation over a shared sample-count model appears mainly once a vessel has about ten or more passages of its own, although for sparse commercial craft fine-tuning already helps within the one-to-three-passage band (Table~\ref{tab:A3}). The four primary fleet, weighting, and fine-tuning findings held in the pre-registered replication on eight further weeks. For maritime applications, client weighting and personalisation, rather than federation itself, determine which vessels benefit, and physics baselines should be the reference against which learned forecasts are judged.

\section*{Funding}
This work was supported by the Center of Excellence for Artificial Intelligence and Innovation at the University of Doha for Science and Technology, which provided Google Cloud access for the computational experiments.

\section*{Competing interests}
The author declares none.

\section*{Data and code availability}
{\sloppy AIS data are public-domain US Government data from the National Oceanic and Atmospheric Administration (NOAA) MarineCadastre \citep{noaa_ais}. Code, configuration, frozen hyper-parameters, per-vessel results of all runs, the protocol, the replication pre-registration, and the decision log are available at \url{https://github.com/bsciftler/fl-ais-vessel-forecasting} and archived at \url{https://doi.org/10.5281/zenodo.24865501}; the full study is reproduced with one command (\texttt{./reproduce.sh}).\par}

\section*{Use of generative AI}
Cursor (Cursor IDE agent; URL: \url{https://cursor.com}) and Claude (Anthropic Claude~4 Sonnet and Opus family models; accessed via \url{https://claude.ai} and within Cursor) were used under the author's direction between June and December 2026, mainly to assist with software implementation of the experimental pipeline and scripting of statistical summaries, and to help align spelling and wording from the author's American English draft to British English for journal submission. Grammarly was used for routine spelling and phrasing checks. The scientific content, study design, and interpretation are the author's own. All experimental protocols, hypotheses, statistical analyses, and numerical outputs were designed, executed via deterministic scripts, and verified by the author, who takes full responsibility for the accuracy, originality, and integrity of the work.


\clearpage

\appendix
\section{Supplementary results}
\guide{Keep the main text within $\approx$20 pages. Move here (or into the supplementary file, max 10 MB per file): equal-update tables, results by vessel type, the sensitivity analysis excluding sailing/pleasure craft, P1--P4 in full, and the tuning grid (validation only).}
Tables~\ref{tab:A1}--\ref{tab:A4} give the equal-update results, the paired differences by vessel type, the sensitivity analysis excluding sailing and pleasure craft, and the full tuning grid. All are generated from the result files by \texttt{scripts/paper\_tables.py}.
\FloatBarrier
\begin{table}[htbp]
\processtable{Equal cumulative client updates: test error at +5 min [m] (vessel-equal, mean of five seeds), paired difference versus CV for sparse vessels, and data exchanged [GB].\label{tab:A1}}
{\small\setlength{\tabcolsep}{4pt}\begin{tabular}{lrrrrcr}
\toprule
Arm & All & Sparse & Rich & Turning & Sparse vs CV [95\% CI] & GB \\
\midrule
CV & 463.0 & 429.3 & 471.3 & 891.5 & --- &  \\
CTRV & 573.1 & 540.8 & 581.1 & 921.1 & +111.6 [+91.1, +133.7] &  \\
Linear fit & 585.8 & 536.2 & 598.1 & 1171.1 & +106.9 [+80.7, +129.5] &  \\
Local & 429.2 & 480.2 & 416.6 & 742.4 & +50.9 [+27.0, +78.0] &  \\
Pooled & 413.9 & 423.2 & 411.6 & 707.7 & $-$6.0 [$-$33.1, +12.2] &  \\
FedAvg 25\% & 432.0 & 440.9 & 429.8 & 715.3 & +11.6 [$-$14.0, +31.7] & 72.2 \\
FedAvg 50\% & 432.5 & 438.4 & 431.1 & 715.5 & +9.1 [$-$17.9, +29.9] & 85.2 \\
FedAvg 100\% & 435.6 & 445.3 & 433.2 & 717.0 & +16.1 [$-$10.3, +36.4] & 98.1 \\
FedAvg 100\% uniform & 419.7 & 404.7 & 423.4 & 719.4 & $-$24.5 [$-$42.3, $-$11.5] & 94.3 \\
FedAvg 25\% + FT & 408.2 & 433.5 & 402.0 & 683.5 & +4.3 [$-$20.3, +22.9] & 72.2 \\
FedAvg 50\% + FT & 408.2 & 432.0 & 402.3 & 682.4 & +2.7 [$-$23.2, +23.1] & 85.2 \\
FedAvg 100\% + FT & 408.2 & 435.0 & 401.6 & 682.8 & +5.8 [$-$18.8, +25.7] & 98.1 \\
FedAvg 100\% uniform + FT & 401.7 & 408.4 & 400.0 & 679.9 & $-$20.9 [$-$39.4, $-$6.1] & 94.3 \\
\bottomrule
\end{tabular}}{}
\end{table}

\begin{table}[htbp]
\processtable{Mean paired difference in test error versus Local by vessel type [m] (fixed rounds; negative = better than Local). FA = FedAvg; unif. = uniform client weights at 100\% participation. High-speed craft and dredge/dive/military have only four vessels each.\label{tab:A2}}
{\small\setlength{\tabcolsep}{4pt}\begin{tabular}{lrrrrrrr}
\toprule
Vessel type & $n$ & CV & Pooled & FA 25\% & FA unif. & FA 25\% +FT & FA unif. +FT \\
\midrule
Cargo & 38 & +11.0 & $-$1.3 & +12.6 & $-$10.6 & $-$22.8 & $-$30.2 \\
Dredge/dive/military & 4 & +14.6 & +19.4 & +13.1 & $-$20.4 & $-$9.8 & $-$34.3 \\
Fishing & 13 & $-$82.4 & $-$4.9 & +11.0 & $-$28.3 & $-$0.6 & $-$32.6 \\
High-speed craft & 4 & +310.9 & $-$80.7 & +91.8 & +206.8 & $-$18.8 & +97.2 \\
Other & 75 & +51.3 & +2.5 & +6.8 & $-$0.9 & $-$14.5 & $-$16.0 \\
Passenger/ferry & 178 & +181.8 & $-$0.1 & +69.5 & +93.6 & $-$12.6 & +13.7 \\
Sailing/pleasure & 438 & $-$22.1 & $-$29.7 & $-$18.4 & $-$52.7 & $-$29.8 & $-$51.6 \\
Special craft & 35 & +62.0 & $-$8.4 & $-$25.5 & $-$42.3 & $-$34.1 & $-$45.0 \\
Tanker & 16 & +13.2 & $-$12.1 & $-$4.9 & $-$8.8 & $-$15.2 & $-$17.5 \\
Towing & 138 & +17.7 & $-$8.9 & $-$7.9 & $-$7.0 & $-$14.1 & $-$13.4 \\
Tug & 19 & +13.8 & $-$7.8 & $-$7.4 & $-$8.9 & $-$12.7 & $-$14.9 \\
Unknown & 11 & +38.4 & +23.1 & +18.7 & +3.7 & +8.4 & $-$2.1 \\
\bottomrule
\end{tabular}}{}
\end{table}

\begin{table}[htbp]
\processtable{Sensitivity analysis excluding sailing/pleasure craft (531 vessels: 62 sparse, 469 rich): paired difference [m] with 95\% vessel-bootstrap interval (fixed rounds). Columns vs Local are pre-specified; Sparse vs CV is a post-hoc addition.\label{tab:A3}}
{\small\setlength{\tabcolsep}{4pt}\begin{tabular}{lcccc}
\toprule
Arm & Sparse vs Local & Sparse vs CV & Rich vs Local & All vs Local \\
\midrule
CV & $-$8.8 [$-$26.7, +7.5] & --- & +91.5 [+75.3, +108.2] & +79.8 [+65.2, +95.1] \\
Pooled & $-$20.6 [$-$38.4, $-$4.4] & $-$11.8 [$-$20.7, $-$3.4] & $-$1.1 [$-$11.6, +9.5] & $-$3.4 [$-$13.0, +6.2] \\
FedAvg 25\% & $-$19.1 [$-$39.1, $-$0.5] & $-$10.3 [$-$22.8, +0.6] & +28.0 [+17.5, +38.9] & +22.5 [+12.8, +32.5] \\
FedAvg 100\% uniform & $-$30.5 [$-$50.4, $-$13.3] & $-$21.8 [$-$30.1, $-$14.2] & +33.6 [+22.0, +45.7] & +26.1 [+15.6, +37.3] \\
FedAvg 25\% + FT & $-$30.0 [$-$46.3, $-$16.0] & $-$21.2 [$-$37.4, $-$6.3] & $-$12.8 [$-$18.9, $-$6.8] & $-$14.8 [$-$20.6, $-$9.0] \\
FedAvg 100\% uniform + FT & $-$37.0 [$-$53.7, $-$22.5] & $-$28.2 [$-$40.8, $-$17.2] & $-$3.8 [$-$10.3, +2.6] & $-$7.7 [$-$13.9, $-$1.5] \\
\bottomrule
\end{tabular}}{Sparse vs CV uses the post-hoc non-leisure sparse subgroup ($n=62$).}
\end{table}

\begin{table}[htbp]
\processtable{Hyper-parameter tuning on the validation weeks (seed 0; CV validation error 502.0 m): every validation-only tuning run, sorted by arm and validation error. The selected configurations (first row of each arm) were frozen for all final runs.\label{tab:A4}}
{\small\setlength{\tabcolsep}{4pt}\begin{tabular}{lrrrrr}
\toprule
Arm & lr & $K$ & Rounds & Validation [m] & Best round \\
\midrule
FedAvg 100\% & 0.01 & 10 & 1000 & 455.1 & 880 \\
FedAvg 100\% & 0.01 & 20 & 1000 & 458.2 & 830 \\
FedAvg 100\% & 0.003 & 20 & 1000 & 462.0 & 990 \\
FedAvg 100\% & 0.003 & 20 & 400 & 464.1 & 390 \\
FedAvg 100\% & 0.003 & 5 & 400 & 464.9 & 400 \\
FedAvg 100\% & 0.003 & 10 & 400 & 465.4 & 310 \\
FedAvg 100\% & 0.01 & 40 & 1000 & 466.1 & 860 \\
FedAvg 100\% & 0.003 & 40 & 1000 & 468.4 & 430 \\
FedAvg 100\% & 0.001 & 20 & 400 & 469.8 & 380 \\
FedAvg 100\% & 0.03 & 20 & 1000 & 471.0 & 80 \\
FedAvg 100\% & 0.001 & 10 & 400 & 474.8 & 370 \\
FedAvg 100\% & 0.001 & 5 & 400 & 476.7 & 400 \\
FedAvg 100\% & 0.0003 & 5 & 400 & 479.8 & 380 \\
FedAvg 100\% & 0.0003 & 10 & 400 & 481.4 & 330 \\
FedAvg 100\% & 0.0003 & 20 & 400 & 481.9 & 380 \\
Local & 0.0003 & --- & 400 & 463.8 & --- \\
Local & 0.001 & --- & 400 & 464.0 & --- \\
Local & 0.0001 & --- & 400 & 464.3 & --- \\
Local & 0.003 & --- & 400 & 469.9 & --- \\
Pooled & 0.001 & --- & 3000 & 430.7 & 3000 \\
Pooled & 0.003 & --- & 3000 & 431.8 & 2450 \\
Pooled & 0.003 & --- & 1000 & 434.6 & 900 \\
Pooled & 0.003 & --- & 400 & 439.1 & 400 \\
Pooled & 0.01 & --- & 1000 & 439.4 & 690 \\
Pooled & 0.001 & --- & 400 & 440.0 & 380 \\
Pooled & 0.0003 & --- & 400 & 450.9 & 290 \\
\bottomrule
\end{tabular}}{Local: validation error at the best common round; per-vessel selection is applied in the final runs.}
\end{table}

\clearpage

\end{document}